\documentclass[11pt]{article}

\usepackage[preprint]{acl}
\usepackage{times}
\usepackage{latexsym}
\usepackage[T1]{fontenc}
\usepackage[utf8]{inputenc}
\usepackage{microtype}
\usepackage{inconsolata}
\usepackage{amsmath}
\usepackage{amssymb}
\usepackage{amsthm}
\usepackage{booktabs}
\usepackage{graphicx}
\usepackage{xcolor}
\usepackage{enumitem}
\usepackage{xspace}
\usepackage{tikz}
\usetikzlibrary{arrows.meta,calc,positioning}
\usepackage{algorithm}
\usepackage{algpseudocode}

\newtheorem{proposition}{Proposition}
\newcommand{\method}{\textup{\textsc{Hedge}}\xspace}
\newcommand{\rb}{\bar\rho}

\title{Verifying and Repairing LLM Reasoning When Step Dependencies Are Uncertain}

\author{
Zekai Wu$^{1}$,
Yuchen Fang$^{2}$,
Xiaodong Chen$^{2}$,
Haoran Qiu$^{1}$,
Shuhan Liang$^{1}$\\
$^{1}$School of Computer Science and Technology, Beijing Institute of Technology\\
$^{2}$College of Computer Science, Beijing University of Technology
}

\begin{document}
\maketitle

\begin{abstract}
Graph-based verification of language-model reasoning compiles a draft into
claims and dependency edges, checks claims whose errors would reach the answer,
and repairs a refuted claim by regenerating its descendants.  All three steps
trust the compiled edges, yet compilers omit many dependencies, so repairs keep
contaminated claims.  We present \method, which gives every earlier claim a
calibrated probability of being a parent and bounds reach probabilities with a
recursion that is exact on forests and an upper bound on any graph.  After a
refutation, \method regenerates the cheapest set of claims that misses a true
dependent with probability at most $\delta$, asks cheap edge probes where they
decide that set, and tests every repair against all stored counterexamples,
which never rejects a correct repair.  The same bounds decide which claims to
check while the draft is still being written.  With Qwen2.5-7B on GSM8K,
ProofWriter, Blocksworld, and HumanEval, \method reaches 81.5\% macro accuracy,
3.9 points above verification over compiled edges, whose repairs keep a
contaminated claim 18.9\% of the time against 7.4\% for \method, within its
bound of 10\%, and it outperforms checking every claim with 32\% fewer tokens.
\end{abstract}

\section{Introduction}
\label{sec:intro}

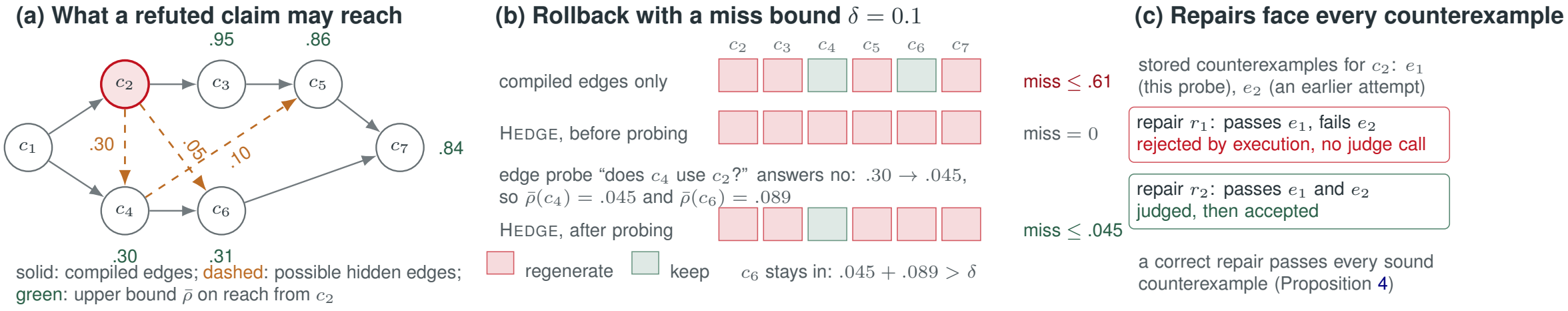
\begin{figure*}[t]
\centering
\resizebox{\textwidth}{!}{% Overview of HEDGE on the toy graph of Appendix B.
% Requires: tikz (arrows.meta, calc, positioning), xcolor, amssymb.
\definecolor{hInk}{HTML}{263238}
\definecolor{hFor}{HTML}{2D6A4F}
\definecolor{hRed}{HTML}{C1121F}
\definecolor{hSand}{HTML}{BC6C25}
\def\fsm{\fontsize{7}{8.4}\selectfont}
\begin{tikzpicture}[
  >=Latex, font=\sffamily,
  head/.style={anchor=west, text=hInk, font=\sffamily\small\bfseries},
  note/.style={text=hInk!80, font=\sffamily\fsm, align=left, anchor=north west},
  cl/.style={circle, draw=hInk!70, fill=white, line width=0.6pt, minimum size=6.4mm,
    inner sep=0pt, font=\sffamily\scriptsize, text=hInk},
  bad/.style={cl, draw=hRed, fill=hRed!12, line width=0.9pt},
  lst/.style={->, hInk!65, line width=0.6pt},
  lat/.style={->, hSand, line width=0.7pt, dashed},
  rb/.style={font=\sffamily\fsm, text=hFor!90!black},
  slot/.style={draw=hInk!30, minimum width=5.2mm, minimum height=4.4mm, inner sep=0pt,
    font=\sffamily\fsm},
  rg/.style={slot, fill=hRed!15, draw=hRed!70},
  kp/.style={slot, fill=hFor!15, draw=hFor!70},
]
% ======================================================== (a) graph
\node[head] at (-0.3,3.25) {(a) What a refuted claim may reach};
\node[cl]  (c1) at (0,1.5) {$c_1$};
\node[bad] (c2) at (1.3,2.35) {$c_2$};
\node[cl]  (c3) at (2.6,2.35) {$c_3$};
\node[cl]  (c4) at (1.3,0.65) {$c_4$};
\node[cl]  (c5) at (3.9,2.35) {$c_5$};
\node[cl]  (c6) at (2.6,0.65) {$c_6$};
\node[cl]  (c7) at (5.0,1.5) {$c_7$};
\draw[lst] (c1) -- (c2); \draw[lst] (c1) -- (c4);
\draw[lst] (c2) -- (c3); \draw[lst] (c3) -- (c5);
\draw[lst] (c4) -- (c6); \draw[lst] (c5) -- (c7); \draw[lst] (c6) -- (c7);
\draw[lat] (c2) -- node[left, font=\sffamily\fsm, text=hSand, pos=0.45] {.30} (c4);
\draw[lat] (c2) -- node[above, font=\sffamily\fsm, text=hSand, pos=0.62, sloped] {.05} (c6);
\draw[lat] (c4) -- node[below, font=\sffamily\fsm, text=hSand, pos=0.55, sloped] {.10} (c5);
\node[rb, above=0.5mm of c3] {.95};
\node[rb, above=0.5mm of c5] {.86};
\node[rb, below=0.5mm of c4] {.30};
\node[rb, below=0.5mm of c6] {.31};
\node[rb, right=0.5mm of c7] {.84};
\node[note] at (-0.3,0.05)
  {solid: compiled edges; \textcolor{hSand}{dashed}: possible hidden edges;\\
   \textcolor{hFor!90!black}{green}: upper bound $\bar\rho$ on reach from $c_2$};

% ======================================================== (b) rollback
\node[head] at (6.15,3.25) {(b) Rollback with a miss bound $\delta=0.1$};
\def\sR{r}
\foreach \n [count=\k from 0] in {2,3,4,5,6,7}
  \node[font=\sffamily\fsm, text=hInk!70] at (9.55+\k*0.6,2.85) {$c_\n$};
% rows: label, pattern
\node[note, text width=2.55cm] at (6.2,2.62) {compiled edges only};
\foreach \s [count=\k from 0] in {r,r,k,r,k,r}
  {\ifx\s\sR\node[rg] at (9.55+\k*0.6,2.47) {};\else\node[kp] at (9.55+\k*0.6,2.47) {};\fi}
\node[note, text=hRed!80!black] at (13.25,2.62) {miss $\le$ .61};
\node[note, text width=2.55cm] at (6.2,1.92) {\textsc{Hedge}, before probing};
\foreach \s [count=\k from 0] in {r,r,r,r,r,r}
  {\ifx\s\sR\node[rg] at (9.55+\k*0.6,1.77) {};\else\node[kp] at (9.55+\k*0.6,1.77) {};\fi}
\node[note] at (13.25,1.92) {miss $=0$};
\node[note, text width=7.4cm] at (6.2,1.37)
  {edge probe ``does $c_4$ use $c_2$?'' answers no: $.30\to.045$,\\
   so $\bar\rho(c_4)=.045$ and $\bar\rho(c_6)=.089$};
\node[note, text width=2.55cm] at (6.2,0.62) {\textsc{Hedge}, after probing};
\foreach \s [count=\k from 0] in {r,r,k,r,r,r}
  {\ifx\s\sR\node[rg] at (9.55+\k*0.6,0.47) {};\else\node[kp] at (9.55+\k*0.6,0.47) {};\fi}
\node[note, text=hFor!90!black] at (13.25,0.62) {miss $\le$ .045};
\node[rg, minimum width=3.6mm, minimum height=3mm] at (6.35,-0.05) {};
\node[note] at (6.55,0.06) {regenerate};
\node[kp, minimum width=3.6mm, minimum height=3mm] at (8.3,-0.05) {};
\node[note] at (8.5,0.06) {keep};
\node[note] at (9.45,0.06) {$c_6$ stays in: $.045+.089>\delta$};

% ======================================================== (c) regression suite
\node[head] at (14.75,3.25) {(c) Repairs face every counterexample};
\node[note, text width=4.3cm] at (14.8,2.85)
  {stored counterexamples for $c_2$: $e_1$ (this probe), $e_2$ (an earlier attempt)};
\node[draw=hRed!70, rounded corners=2pt, inner sep=3pt, font=\sffamily\fsm, text=hInk,
  anchor=north west, text width=4.1cm] at (14.8,2.05)
  {repair $r_1$: passes $e_1$, fails $e_2$\\ \textcolor{hRed}{rejected by execution, no judge call}};
\node[draw=hFor!80, rounded corners=2pt, inner sep=3pt, font=\sffamily\fsm, text=hInk,
  anchor=north west, text width=4.1cm] at (14.8,1.15)
  {repair $r_2$: passes $e_1$ and $e_2$\\ \textcolor{hFor!90!black}{judged, then accepted}};
\node[note, text width=4.3cm] at (14.8,0.2)
  {a correct repair passes every sound\\counterexample (Proposition~\ref{prop:suite})};
\end{tikzpicture}}
\caption{\method on the toy graph of Appendix~\ref{app:example}.
\textbf{(a)}~Claim $c_2$ has been refuted.  Solid arrows are compiled edges,
dashed arrows possible hidden edges with their probabilities, and the green
numbers are upper bounds $\rb$ on the probability that each claim depends on
$c_2$, transitively.  \textbf{(b)}~Regenerating only the compiled descendants
of $c_2$ keeps $c_4$ and $c_6$ and may miss a dependent with probability up to
0.61.  With $\delta=0.1$, \method regenerates every claim after $c_2$; an edge
probe that finds $c_4$ independent of $c_2$ lowers its bound to 0.045, and
\method then keeps $c_4$, while $c_6$ stays in because excluding both would
exceed $\delta$.  \textbf{(c)}~Repairs of $c_2$ are executed against every
stored counterexample before a judge is called: $r_1$ repeats the failure of
$e_2$ and is rejected at no judge cost.}
\label{fig:overview}
\end{figure*}

A long reasoning trace is mostly correct, and verifying all of it is
wasteful.  Graph-based verification therefore compiles a draft into atomic
claims and dependency edges \citep{fang2025gov,cao2023graphreason}.  The graph
tells the search which claims matter, those whose errors reach the answer, and
what a refuted claim invalidates, its descendants, so that repair regenerates
only those and keeps the rest.

Every one of these decisions trusts the edges, and compiled edges are
unreliable in a particular direction.  A compiler asked to list what each claim
relies on lists the obvious premises and omits the incidental ones: a quantity
reused three steps later, a constraint applied implicitly, a case split that
conditions everything after it.  An omitted edge does double damage.  It
lowers the influence of the parent, so the search checks it later or not at
all, and when the parent is refuted, its unlisted dependents are kept although
they were derived from a false claim.  Nothing in the graph signals that a
kept claim is contaminated.

\method makes the uncertainty explicit and acts on it.  Every earlier claim is
a possible parent, with a probability calibrated from the compiler's listing
and from cheap evidence such as shared quantities.  Exact reachability under
such a distribution is intractable \citep{valiant1979complexity}, but an
upper bound computed in one pass over the claims is exact when the possible
edges form a forest, and it is the right quantity for repair: it bounds the
chance that a kept claim depends on a refuted one.  After a refutation,
\method regenerates the cheapest set of claims that keeps this chance below a
target $\delta$, and it asks a cheap question, ``does this claim use that
one?'', before regenerating a claim whose dependence is in doubt
(Figure~\ref{fig:overview}).  Repairs are checked against every counterexample
the search has found for the claim, so a repair cannot reintroduce a refuted
failure.

With Qwen2.5-7B-Instruct on GSM8K, ProofWriter, Blocksworld, and HumanEval,
\method reaches 81.5\% macro accuracy, 3.9 points above verification over compiled
edges and 1.0 point above checking every claim, which costs 47\% more tokens.
Repairs over compiled edges keep a contaminated claim 18.9\% of the time; \method
keeps one 7.4\% of the time with $\delta=0.1$ while regenerating about half of
each suffix, and the measured miss stays below $\delta$ at every setting we try.

Our contributions are:
\begin{itemize}[leftmargin=*,nosep]
  \item \textbf{Uncertain dependencies.}  A calibrated edge model over all
  earlier claims and a reach bound that is exact on forests and an upper bound
  on any graph; expected influence keeps the coverage objective of check
  allocation submodular.
  \item \textbf{Rollback with a miss bound.}  The set of claims to regenerate
  is the cheapest that keeps the probability of keeping a true dependent below
  $\delta$, chosen greedily within one claim's cost of the optimum, and edge
  probes resolve the dependencies that decide it.
  \item \textbf{A counterexample suite for repairs.}  Repairs are executed
  against all stored counterexamples of their claim, which rejects repeated
  failures without a judge and never rejects a correct repair.
  \item \textbf{Verification while drafting.}  The same bounds estimate the
  future tokens exposed to a new claim, so \method checks a claim during
  drafting when the expected regeneration it avoids exceeds the check's cost.
\end{itemize}

\section{Preliminaries}
\label{sec:prelim}

\paragraph{Claims and outputs.}
A draft for problem $x$ is compiled into claims $c_1,\dots,c_n$ in generation
order, each with the tokens $t_i$ it took to generate.  A set $O$ of
answer-bearing claims carries weights $w_o$.  Claim $c_i$ \emph{depends} on
$c_j$, $j<i$, if $c_i$ cannot be justified without $c_j$; the true dependency
graph $G^\star$ is unknown, and the compiler lists a subset of edges $E_0$
that may also contain mistakes.

\paragraph{Checks.}
A probe of claim $c_i$ attempts a counterexample under the claim's premises,
costs $d_i$ tokens, and is judged by execution, symbolic substitution, or a
separate judge model.  It refutes a faulty claim with sensitivity $s_i$ and a
correct one with false-alarm rate $f_i$, and the error probability $p_i$ of
each claim is estimated by a calibrated verifier.  A refuted claim is
regenerated under its premises, and so must every claim that depends on it;
a dependent that is kept after a refutation is a \emph{missed dependent}.

\paragraph{Budget.}
Every generated token, of compilation, checks, judges, edge probes, and
repairs, counts toward a per-problem budget $B$.

\section{\method}
\label{sec:method}

\subsection{An Edge Model}
\label{sec:edges}

\method assigns every ordered pair $j<i$ a probability $\pi_{ji}$ that $c_i$
depends on $c_j$, and treats edges as independent.  Listed edges receive the
compiler's confidence, calibrated on a development set; unlisted pairs receive
a small probability predicted from features of the pair: whether $c_i$ reuses
a number, variable, or entity introduced by $c_j$, whether $c_j$ is a case
assumption still in force, and the distance between them
(Appendix~\ref{app:edges}).  Listed edges can therefore be doubted and
unlisted ones suspected, and both kinds of error enter the bounds below.

\paragraph{Reach bounds.}
Let $\rho_{ji}$ be the probability that $c_i$ depends on $c_j$ transitively.
Computing it exactly is the network reliability problem, which is \#P-hard
\citep{valiant1979complexity}.  \method uses instead
\begin{equation}
  \rb_{jj}=1,\qquad
  \rb_{ji}=1-\prod_{j\le k<i}\bigl(1-\pi_{ki}\,\rb_{jk}\bigr),
  \label{eq:reach}
\end{equation}
computed in topological order in $O(n^2)$ time per source claim.
Proposition~\ref{prop:reach} shows that $\rb_{ji}\ge\rho_{ji}$, with equality when the
possible edges from $c_j$ form a forest.  The expected influence of a claim is
$\bar I_i=\sum_{o\in O}w_o\,\rb_{io}$.

\subsection{Allocating Checks}
\label{sec:route}

\method checks claims in decreasing order of the expected output risk a probe
removes per token,
\begin{equation}
  \frac{\hat p_i\,s_i}{d_i}\,\bar I_i,
\end{equation}
updating $\hat p_i$ after a probe that passes by Bayes' rule with $s_i$ and $f_i$.
Expected influence is what changes: a claim whose compiled out-degree is zero
but whose quantities recur later now has influence.  Because the coverage
objective is submodular for every fixed graph, its expectation over the edge
model is submodular as well (Proposition~\ref{prop:route}), so greedy allocation
keeps its approximation guarantee under uncertain edges.

\subsection{Rollback with a Miss Bound}
\label{sec:rollback}

When claim $c_r$ is refuted, \method regenerates $c_r$ and a set $R$ of later
claims.  A true dependent of $c_r$ outside $R$ is missed, and by a union bound
\begin{equation}
  \Pr[\text{some dependent is missed}]\le\sum_{j>r,\ j\notin R}\rb_{rj}.
  \label{eq:miss}
\end{equation}
\method chooses the $R$ with the fewest regenerated tokens subject to this sum
being at most $\delta$.  Keeping claim $j$ saves $t_j$ tokens and spends $\rb_{rj}$
of the budget $\delta$, so this is a knapsack problem over the claims to keep.
\method keeps claims greedily in decreasing order of $t_j/\rb_{rj}$ while the
budget allows, which is optimal for the fractional relaxation and regenerates at
most $\max_j t_j$ more tokens than the best set (Proposition~\ref{prop:rollback}).

\paragraph{Value-preserving regeneration.}
A claim in $R$ is regenerated conditioned on the repaired $c_r$.  If its
normalized value does not change, the original claim is kept, so a claim that
was included only as a hedge, and in fact does not depend on $c_r$, propagates
nothing.  If it changes, the change is evidence that the edge was present, and
the claim's own dependents are re-bounded.

\paragraph{Edge probes before regeneration.}
Some claims are in $R$ only because their dependence on $c_r$ is uncertain.
Before regenerating, \method may ask an \emph{edge probe}, a short yes-or-no
query whether $c_j$ uses $c_k$, with accuracy calibrated on the development set.
Its answer updates $\pi_{kj}$ by Bayes' rule, and the rollback is re-solved.
\method asks the probe with the largest expected reduction in regenerated
tokens, computed by solving the rollback for both answers, and stops when no
probe is expected to save more tokens than it costs.  In
Figure~\ref{fig:overview}, one probe removes $c_4$ from the rollback.

\subsection{A Counterexample Suite for Repairs}
\label{sec:suite}

A refuting probe produces a counterexample: an assignment or derivation in
which the premises of $c_r$ hold and $c_r$ fails.  \method stores every
counterexample found for a claim, keyed by the claim and its premises.  A repair
candidate for $c_r$ is first executed against all stored counterexamples
whose premises it shares, which costs no model tokens when the judge is
executable, and only candidates that pass all of them are sent to the judge.  A
repair that would fail an earlier counterexample, the most common way repairs
fail, is thus rejected cheaply, and the suite grows with every refutation.
Proposition~\ref{prop:suite} shows that the filter never rejects a correct
repair.

\begin{algorithm}[t]
\caption{\method}
\label{alg:hedge}
\small
\begin{algorithmic}[1]
\State compile claims; estimate $\pi$, $\hat p$, $s$, $f$, $d$; compute $\rb$
\While{budget remains and estimated output risk $>\epsilon$}
  \State probe $i\gets\arg\max_j \hat p_j s_j\bar I_j/d_j$
  \If{the probe passes}
    \State update $\hat p_i$
  \Else
    \State store the counterexample in the suite of $c_i$
    \State $R\gets$ cheapest rollback with Eq.~\ref{eq:miss} $\le\delta$
    \While{an edge probe saves more than it costs}
      \State ask it; update $\pi$, $\rb$, and $R$
    \EndWhile
    \Repeat\ sample a repair of $c_i$
    \Until{it passes the suite and the judge}
    \State regenerate $R$, keeping unchanged values
  \EndIf
\EndWhile
\end{algorithmic}
\end{algorithm}

\subsection{Verifying while Drafting}
\label{sec:stream}

Checks after a complete draft come too late for claims found faulty: every
descendant has already been generated and must be regenerated.  During
drafting, \method estimates the tokens that future claims will spend depending
on a new claim $c_t$,
\begin{equation}
  \hat F_t=\mathbb E\Bigl[\sum_{j>t}t_j\,\mathbf 1[c_t\leadsto c_j]\Bigr],
\end{equation}
from the remaining length predicted for the draft and the edge model's
probability that a future claim of each type depends on a claim like $c_t$.
It pauses to probe $c_t$ when $\hat p_t s_t\hat F_t>d_t$, the expected
regeneration avoided exceeding the probe's cost, and otherwise leaves $c_t$ to
the allocation after the draft.  A refutation during drafting repairs $c_t$
before anything is built on it.

\begin{table*}[t]
\centering
\small
\setlength{\tabcolsep}{6pt}
\begin{tabular}{@{}lcccccc@{}}
\toprule
Method & GSM8K & ProofWriter & Blocksworld & HumanEval & Macro & Tokens \\
\midrule
Direct generation & 85.0 & 80.5 & 57.6 & 72.0 & 73.8 & 1.5K \\
Compiled-graph verification & 88.2 & 84.3 & 62.1 & 75.6 & 77.6 & 12.1K \\
Compiled graph + suffix rollback & 90.0 & 86.0 & 64.5 & 77.1 & 79.4 & 18.9K \\
Verify every claim & 91.0 & 87.0 & 66.0 & 78.0 & 80.5 & 22.7K \\
\method, no checks while drafting & 90.9 & 87.0 & 66.4 & 78.5 & 80.7 & 16.8K \\
\method & \textbf{91.5} & \textbf{87.8} & \textbf{67.2} & \textbf{79.3} & \textbf{81.5} & 15.4K \\
\midrule
Oracle dependency graph & 92.2 & 88.6 & 69.0 & 80.6 & 82.6 & 13.8K \\
\bottomrule
\end{tabular}
\caption{Accuracy (\%; pass@1 on HumanEval) with Qwen2.5-7B-Instruct as
generator and Qwen2.5-14B-Instruct as verifier, averaged over three seeds, and
generated tokens per problem, all checks and repairs included.  Bold marks the
best non-oracle method.}
\label{tab:main}
\end{table*}

\section{Analysis}
\label{sec:analysis}

\paragraph{Reach bounds.}
The recursion of Equation~\ref{eq:reach} errs only on the safe side.

\begin{proposition}[Reach bound]
\label{prop:reach}
Under independent edges, $\rb_{ji}\ge\rho_{ji}$ for all $j\le i$, with equality when
every claim has at most one possible parent that $c_j$ can reach.
\end{proposition}

\noindent\textit{Proof sketch.}
The event that $c_j$ reaches $c_i$ is the union over $k$ of the events that
$c_j$ reaches $c_k$ and the edge from $c_k$ to $c_i$ is present.  These events are
increasing in the set of present edges, so by the Harris inequality
\citep{harris1960lower} their complements are positively correlated, and the
probability of the union is at most one minus the product of the complements'
probabilities.  Each event has probability $\pi_{ki}\rho_{jk}$, since the edge into
$c_i$ is independent of the edges that decide whether $c_j$ reaches $c_k$.
Induction in topological order, with the recursion increasing in each
argument, gives the bound.  When at most one term is nonzero, the union has a
single event and the bound is exact.  Appendix~\ref{app:proofs} gives the
details.\hfill$\square$

\paragraph{Allocation.}
Uncertain edges do not break the guarantee of greedy allocation.

\begin{proposition}[Expected coverage]
\label{prop:route}
For a fixed graph $G$, let $F_G(S)=\sum_o w_o\bigl[1-\prod_{i\in S,\,i\leadsto_G o}(1-q_i)\bigr]$
with $q_i=p_is_i$.  Then $\mathbb E_G[F_G(S)]$ is normalized, monotone, and
submodular, and greedy selection of $K$ uniform-cost probes attains a $(1-1/e)$
fraction of the optimum.
\end{proposition}

\noindent\textit{Proof.}
Each $F_G$ is a weighted coverage function and hence normalized, monotone,
and submodular; these properties are preserved by nonnegative combinations, and
an expectation over $G$ is one.  The greedy bound follows as for any monotone
submodular function under a cardinality constraint.\hfill$\square$

\paragraph{Rollback.}
The miss bound holds whatever the true graph is, given calibrated edges.

\begin{proposition}[Rollback]
\label{prop:rollback}
The rollback chosen by \method misses a true dependent of $c_r$ with
probability at most $\delta$, and it regenerates at most $\max_jt_j$ tokens more
than the cheapest rollback that satisfies the bound of Equation~\ref{eq:miss}.
\end{proposition}

\noindent\textit{Proof.}
A dependent outside $R$ is missed only if $c_r$ reaches it, which has
probability $\rho_{rj}\le\rb_{rj}$ by Proposition~\ref{prop:reach}; the union bound
over the kept claims and the constraint give the first claim.  Keeping claims is
a 0/1 knapsack with values $t_j$, weights $\rb_{rj}$, and capacity $\delta$.  Taking
items in decreasing value-to-weight ratio and stopping at the first that does not
fit yields at least the fractional optimum minus the value of that item, and the
fractional optimum is at least the integral one.  Regenerated tokens are the
total minus the kept value, which gives the second claim.\hfill$\square$

\noindent
Compiled-edge rollback is the special case that trusts $E_0$ completely: it
sets $\pi=1$ on listed edges and $0$ elsewhere, so its implied miss bound is
zero while its true miss probability is not.

\paragraph{The counterexample suite.}
Filtering by stored counterexamples is free of false rejections.

\begin{proposition}[Suite]
\label{prop:suite}
Let a repair $c_r'$ keep the premises of $c_r$, and let each stored
counterexample be sound, an assignment under which the premises hold.  If $c_r'$
follows from its premises, it holds under every stored counterexample, so the
suite never rejects a correct repair; and a repair that fails a stored
counterexample does not follow from its premises.
\end{proposition}

\noindent\textit{Proof.}
A sound counterexample satisfies the premises.  A claim that follows from the
premises holds in every assignment that satisfies them, including the
counterexample, so it passes.  Conversely, failing a counterexample exhibits an
assignment that satisfies the premises and falsifies the repair.\hfill$\square$

\section{Experiments}
\label{sec:experiments}

\subsection{Setup}
\label{sec:setup}

\paragraph{Models and budgets.}
Qwen2.5-7B-Instruct \citep{yang2024qwen25} drafts, compiles claims, and
answers edge probes, and Qwen2.5-14B-Instruct verifies claims and judges
counterexamples and repairs; each runs on its own A100-80GB GPU.  Sampling uses
temperature 0.7 and top-$p$ 0.95, every problem has a budget of 32K generated
tokens, and results are averaged over three generation seeds.  Unless stated
otherwise, $\delta=0.1$.  The edge model and the probe statistics are fitted on
1,024 development problems that overlap neither the test sets nor the audit set
below: 256 GSM8K training questions, 256 ProofWriter development examples, 256
held-out Blocksworld instances, and 256 MBPP problems \citep{austin2021mbpp}
for code, so that HumanEval is evaluated across datasets.  Of these, 768 fit the
logistic edge model and 256, stratified by family, fit the isotonic calibration.

\paragraph{Tasks.}
We use 500 GSM8K problems \citep{cobbe2021training}; 600 depth-5 ProofWriter
problems with balanced labels \citep{tafjord2021proofwriter}; 500 PlanBench
Blocksworld instances \citep{valmeekam2023planbench}; and all 164 HumanEval
problems \citep{chen2021codex}.

\paragraph{Methods.}
All graph methods share the compiler, the verifier, the probes, and the
budget.  \emph{Compiled-graph verification} treats listed edges as present and
unlisted ones as absent, allocates a limited number of checks by error risk
times compiled-graph influence, and regenerates only the compiled descendants of
a refuted claim, without edge probes.  \emph{Compiled graph + suffix rollback}
allocates checks in the same way but regenerates every claim after a refuted
one.  \emph{Verify every claim} checks claims one by one in generation order,
without allocation, and after a refutation regenerates and rechecks the whole
suffix.  The counterexample suite and checks while drafting are off in these
baselines and on only in the configurations that name them; the full \method
row includes both.  The \emph{oracle dependency graph} runs \method with the
adjudicated dependencies in place of the edge model.

\paragraph{Dependency annotation.}
For diagnostics, 200 test problems, 50 per task, carry adjudicated dependency
DAGs (Appendix~\ref{app:annotation}).  On this subset, a repair of $c_r$ has a
\emph{miss} if some kept claim is reachable from $c_r$ in the DAG, and the
\emph{repair-level miss} is the share of repairs with a miss; compiler
precision and recall compare listed edges with the adjudicated direct edges,
and the edge model is scored on every ordered pair of claims against the same
labels.

\paragraph{Metrics.}  \emph{Regenerated suffix} is the share of the claims after a refuted one
that are regenerated.  For the safety analysis, every method also traverses
frozen repair lattices: \emph{oracle reachability} is the share of problems
whose lattice contains a correct terminal, $R^B$ the share that contains one
within the token budget, $R^{\mathrm{post},B}$ the share whose budget-feasible
correct terminal avoids every claim the method kept as an unrepaired dependent,
and the \emph{path loss} is $R^B-R^{\mathrm{post},B}$.

\begin{table}[t]
\centering
\small
\setlength{\tabcolsep}{3pt}
\begin{tabular}{@{}lccc@{}}
\toprule
Rollback & Miss & Regenerated & Edge probes \\
\midrule
Compiled descendants & 18.9\% & 34\% & 0 \\
Full suffix & 0\% & 100\% & 0 \\
\method, no edge probes & 7.1\% & 61\% & 0 \\
\method & 7.4\% & 52\% & 2.7 \\
\midrule
Oracle graph & 0\% & 36\% & 0 \\
\bottomrule
\end{tabular}
\caption{Rollbacks: repair-level miss, share of the suffix regenerated, and
edge probes per repair, with $\delta=0.1$.}
\label{tab:rollback}
\end{table}

\begin{table}[t]
\centering
\small
\setlength{\tabcolsep}{2.5pt}
\begin{tabular}{@{}lccccc@{}}
\toprule
Policy & Oracle & $R^B$ & $R^{\mathrm{post},B}$ & Loss & Acc. \\
\midrule
Compiled graph & 86.3 & 83.7 & 78.9 & 4.8 & 77.6 \\
Compiled + suffix & 86.3 & 83.7 & 83.7 & 0 & 79.4 \\
\method, no probes & 86.3 & 83.7 & 82.6 & 1.1 & 81.0 \\
\method & 86.3 & 83.7 & 82.4 & 1.3 & 81.5 \\
\midrule
Oracle graph & 86.3 & 83.7 & 83.7 & 0 & 82.6 \\
\bottomrule
\end{tabular}
\caption{Frozen-lattice safety (\%): oracle and budget reachability,
post-repair reachability, path loss in points, and the method's accuracy.}
\label{tab:lattice}
\end{table}

\begin{figure}[t]
\centering
\includegraphics[width=\columnwidth]{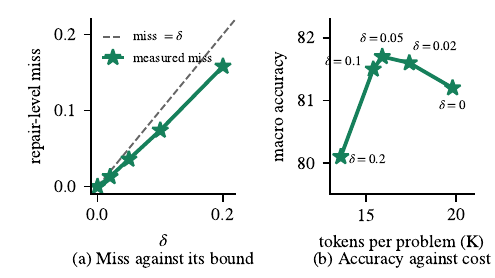}
\caption{Sweeping the miss bound $\delta$.  (a)~Measured repair-level miss
against $\delta$; the dashed line is the bound.  (b)~Macro accuracy against
generated tokens per problem.}
\label{fig:delta}
\end{figure}

\subsection{Main Results}
\label{sec:main}

\method is the most accurate non-oracle method on all four tasks
(Table~\ref{tab:main}).  Its macro accuracy is 81.5\%, 3.9 points above
compiled-graph verification and 2.1 above compiled-graph verification with
suffix rollback, while it uses 18.5\% fewer tokens than the latter.  Checking
every claim reaches 80.5\% with 22.7K tokens; \method is 1.0 point higher with
32\% fewer tokens, which is consistent with spending the checks it saves on more
repairs rather than with a more accurate verifier.  Checking claims during
drafting adds 0.8 points and saves 1.4K tokens.  The oracle dependency graph is
1.1 points higher still and cheaper, 13.8K tokens, because exact dependencies
need neither hedged regeneration nor edge probes.

\subsection{Missed Dependents and Rollback Size}
\label{sec:missed}

Trusting compiled edges leaves a contaminated claim in place after 18.9\% of
repairs (Table~\ref{tab:rollback}).  Regenerating the whole suffix removes every
miss but regenerates nearly three times as many claims as the oracle graph needs.
\method's edge model lowers the miss to 7.1\%, within $\delta=0.1$, at 61\% of the
suffix, and edge probes cut regeneration to 52\% with 2.7 probes per repair.  The
probes raise the measured miss slightly, to 7.4\%, because some of their answers
are wrong.

The measured miss stays below $\delta$ across the sweep
(Figure~\ref{fig:delta}a): 1.3\%, 3.6\%, 7.4\%, and 15.8\% at $\delta$ of 0.02, 0.05,
0.1, and 0.2, which is what the bound of Proposition~\ref{prop:rollback} requires
of calibrated edges.  Accuracy peaks at $\delta=0.05$, 81.7\% with 15.9K tokens,
and $\delta=0.1$ gives up 0.2 points for 0.5K fewer tokens
(Figure~\ref{fig:delta}b).  At $\delta=0.2$, misses double and accuracy falls to
80.1\%; at $\delta=0$, \method regenerates every later claim and reaches 81.2\% with
19.8K tokens.

On frozen lattices (Table~\ref{tab:lattice}), trusting compiled edges loses the
last budget-feasible correct path on 4.8 points of problems, while \method loses
1.3.  \method is nevertheless more accurate than compiled-graph verification with
suffix rollback, which loses nothing, because the budget its rollbacks save
closes more of the gap between reachability and what search actually finds.

\paragraph{Edge model.}
\begin{table}[t]
\centering
\small
\begin{tabular}{@{}lr@{}}
\toprule
Measure & Value \\
\midrule
Compiler edge precision & 90.6\% \\
Compiler edge recall & 68.4\% \\
All-pair edge model AUROC & 0.91 \\
All-pair edge model AUPRC & 0.63 \\
Calibration error after isotonic fit & 0.025 \\
Edge-probe accuracy & 84.1\% \\
Edge-probe ``unsure'' rate & 9.3\% \\
\bottomrule
\end{tabular}
\caption{Compiler and edge-model diagnostics against annotated dependencies.}
\label{tab:edges}
\end{table}
The compiler's edges are mostly right, 90.6\% precision, but it lists only
68.4\% of the true dependencies (Table~\ref{tab:edges}).  The edge model ranks
all pairs with an AUROC of 0.91 and is well calibrated after the isotonic fit,
with an expected calibration error of 0.025, which is what the miss bound needs.
Edge probes are right 84.1\% of the time and answer ``unsure'' 9.3\% of the time.
Most of \method's gain over compiled-graph methods comes from the roughly 32\% of
dependencies that the compiler omits.

\subsection{Repairs and the Counterexample Suite}
\label{sec:suite-results}

\begin{table}[t]
\centering
\small
\setlength{\tabcolsep}{3pt}
\begin{tabular}{@{}lcccc@{}}
\toprule
Suite & Judged & Judge tok. & Repeats & Macro \\
\midrule
None & 2.9 & 3.8K & 34.2\% & 80.6 \\
Latest only & 2.1 & 3.0K & 18.5\% & 81.1 \\
All & \textbf{1.7} & \textbf{2.5K} & \textbf{7.4\%} & \textbf{81.5} \\
\bottomrule
\end{tabular}
\caption{The counterexample suite: repair candidates judged per repair, judge
tokens per problem, share of repairs that repeat an earlier failure, and macro
accuracy.}
\label{tab:suite}
\end{table}

Without the suite, 34.2\% of repairs repeat a failure that an earlier probe had
already found (Table~\ref{tab:suite}).  Testing candidates against the latest
counterexample nearly halves this, to 18.5\%, and testing against all stored counterexamples
lowers it to 7.4\%.  The full suite rejects about 39\% of repair candidates before
the judge sees them, so the judge evaluates 1.7 candidates per repair instead of
2.9 and spends 2.5K tokens per problem instead of 3.8K, and accuracy rises by 0.9
points.  On executable counterexamples, the suite rejected no correct repair, as
Proposition~\ref{prop:suite} guarantees.

\subsection{Verifying while Drafting}
\label{sec:stream-results}

\begin{table}[t]
\centering
\small
\setlength{\tabcolsep}{3pt}
\begin{tabular}{@{}lcccc@{}}
\toprule
Policy & Early & Avoided & Macro & Tokens \\
\midrule
After the draft & 0\% & 0\% & 80.7 & 16.8K \\
Every third claim & 33\% & 31\% & 80.9 & 16.0K \\
Claim risk only & 24\% & 28\% & 81.0 & 15.7K \\
Exposure rule & 22\% & \textbf{39\%} & \textbf{81.5} & \textbf{15.4K} \\
\bottomrule
\end{tabular}
\caption{When to check during drafting: share of claims checked early, share
of faulty-descendant tokens avoided, macro accuracy, and tokens per problem.}
\label{tab:drafting}
\end{table}

The exposure rule of Section~\ref{sec:stream} checks fewer claims during drafting
than a fixed schedule or a risk threshold, 22\% against 33\% and 24\%, but avoids
more of the tokens that would have been built on faulty claims, 39\% against 31\%
and 28\% (Table~\ref{tab:drafting}).  It checks the claims that many future claims
will depend on, which is where an early refutation saves the most, and it is the
most accurate and the cheapest of the four policies.

\subsection{Ablations}
\label{sec:ablation}

Table~\ref{tab:ablation} removes one component at a time.  Trusting compiled
edges costs the most, 3.9 points, and more than doubles the miss rate.  Allocating
checks without expected reach costs 1.7 points, consistent with claims whose
dependents the compiler omitted being checked late.  The two ways of weakening the bound both
raise misses above $\delta$: uncalibrated edge probabilities give 12.6\% and a point
estimate of reach instead of the upper bound gives 11.8\%, costing 1.6 and 1.2
points while saving tokens.  Without the suite, accuracy falls by 0.9 points and
tokens rise by 1.9K, without edge probes by 0.5 points and 1.3K, and without
checks while drafting by 0.8 points and 1.4K.  Keeping every component but regenerating the
whole suffix, $\delta=0$, removes all misses and reaches 81.2\%, 0.3 points below
\method, with 4.4K more tokens per problem.

\begin{table}[t]
\centering
\small
\setlength{\tabcolsep}{3pt}
\begin{tabular}{@{}lccc@{}}
\toprule
Configuration & Macro & Tokens & Miss \\
\midrule
\method & \textbf{81.5} & 15.4K & 7.4\% \\
Trust compiled edges & 77.6 & 12.1K & 18.9\% \\
$-$ edge probes & 81.0 & 16.7K & 7.1\% \\
$-$ counterexample suite & 80.6 & 17.3K & 7.5\% \\
$-$ checks while drafting & 80.7 & 16.8K & 7.3\% \\
Allocation without reach & 79.8 & 15.5K & 7.5\% \\
Uncalibrated edges & 79.9 & 14.6K & 12.6\% \\
Point estimate of reach & 80.3 & 14.2K & 11.8\% \\
$\delta=0$, full suffix & 81.2 & 19.8K & 0\% \\
\bottomrule
\end{tabular}
\caption{Ablations: macro accuracy, tokens per problem, and repair-level miss.}
\label{tab:ablation}
\end{table}

\section{Related Work}
\label{sec:related}

\paragraph{Verification of reasoning.}
Outcome and process verifiers rank solutions or score steps
\citep{cobbe2021training,lightman2024verify}, self-verification and Self-Refine
use the model's own feedback \citep{weng2022large,madaan2023selfrefine}, and
Reflexion carries feedback across attempts \citep{shinn2023reflexion}; models
also tend to endorse their own earlier text \citep{goyal2025think}.  Graph of
Verification verifies a draft compiled into a DAG in topological order
\citep{fang2025gov}, GraphReason merges steps across sampled paths
\citep{cao2023graphreason}, SWAP plans over an entailment graph of reasoning
steps \citep{xiong2025deliberate}, and MLR separates plan descriptors from step
execution \citep{xiong2026enhancing}.  These methods treat the dependency
structure as given; \method models its uncertainty and bounds the errors that
uncertainty causes in allocation and repair.

\paragraph{Allocating checks.}
Test-time compute is allocated across samples, search, and verification
\citep{wang2023selfconsistency,yao2023tree,hao2023reasoning,besta2024graph,snell2025scaling},
and VG-Search studies how often to call a verifier during generation
\citep{chen2025granularity}.  Greedy policies for adaptive information
acquisition have approximation guarantees under adaptive submodularity
\citep{golovin2011adaptive}, and model-based diagnosis chooses measurements to
localize faults in a system description \citep{dekleer1987diagnosing}.
\method's allocation follows these lines; its distinguishing use of the graph is
that influence, repair scope, and the timing of checks all rest on bounds over
an uncertain structure.

\paragraph{Counterexample-guided refinement.}
CEGAR refines program abstractions with spurious counterexamples
\citep{clarke2000cegar}, and counterexample-guided inductive synthesis keeps
every counterexample as a test that later candidates must pass
\citep{solarlezama2006sketching}.  \method applies the second idea to repairs of
reasoning claims, where executable judges make the accumulated tests cheap.

\section{Conclusion}
\label{sec:conclusion}

Verification and repair over claim graphs are only as reliable as the graph,
and compiled graphs omit dependencies.  \method treats dependencies as
uncertain, bounds what a refuted claim may reach, regenerates the cheapest set
of claims that keeps the chance of a missed dependent below a target, asks edge
probes where they decide that set, and checks repairs against every
counterexample found so far.  The same bounds decide when to check a claim
before the rest of the draft is built on it.  On four tasks, \method improves macro
accuracy by 3.9 points over verification with compiled edges, keeps the measured
miss of its repairs below its bound, and needs fewer tokens than checking every
claim.

\section*{Limitations}

\method's guarantees are relative to its edge model.  With calibrated
probabilities, the measured miss stayed below $\delta$ in every setting we tried,
but uncalibrated probabilities or a point estimate of reach raised it to 12.6\% and
11.8\%, above $\delta=0.1$, and correlated omissions by the compiler would make the
bound optimistic.  Edge probes are wrong about one time in six and raise the miss
slightly.  The suite helps where counterexamples can be executed, and the union
bound makes rollbacks conservative when many claims are uncertain: \method
regenerates 52\% of a suffix where exact dependencies would need 36\%.

\bibliography{references}

\newpage
\appendix

\section{Worked Example}
\label{app:example}

This appendix recomputes Figure~\ref{fig:overview}.  Claims $c_1,\dots,c_7$ are
compiled with the edges $c_1\to c_2$, $c_1\to c_4$, $c_2\to c_3$, $c_3\to c_5$,
$c_4\to c_6$, $c_5\to c_7$, and $c_6\to c_7$, and $c_2$ is refuted.  The edge model gives
the compiled edge $c_2\to c_3$ probability 0.95 and the compiled edges $c_3\to c_5$,
$c_4\to c_6$, $c_5\to c_7$, and $c_6\to c_7$ probability 0.9, and it gives three unlisted
edges positive probability: $c_2\to c_4$
with 0.30, because $c_4$ reuses a quantity that $c_2$ introduces, $c_4\to c_5$ with
0.10, and $c_2\to c_6$ with 0.05.

\paragraph{Reach bounds.}
Equation~\ref{eq:reach} from $c_2$ gives
\begin{align*}
\rb_3&=0.95,\qquad \rb_4=0.30,\\
\rb_5&=1-(1-0.9\cdot0.95)(1-0.10\cdot0.30)\\&=0.859,\\
\rb_6&=1-(1-0.9\cdot0.30)(1-0.05)=0.307,\\
\rb_7&=1-(1-0.9\cdot0.859)(1-0.9\cdot0.307)\\&=0.836.
\end{align*}

\paragraph{Rollback.}
Regenerating only the compiled descendants, $c_3$, $c_5$, and $c_7$, keeps $c_4$ and
$c_6$, whose bounds sum to $0.30+0.307=0.61$.  With $\delta=0.1$, neither can be kept,
so \method would regenerate all of $c_3,\dots,c_7$.  An edge probe asks whether
$c_4$ uses $c_2$; with a probe that answers ``no'' with probability 0.9 when the
edge is absent and 0.1 when it is present, a ``no'' lowers $\pi_{24}$ from 0.30 to
$0.3\cdot0.1/(0.3\cdot0.1+0.7\cdot0.9)=0.045$.  The bounds become $\rb_4=0.045$,
$\rb_6=1-(1-0.9\cdot0.045)(1-0.05)=0.089$, $\rb_5=0.856$, and $\rb_7=0.789$.  Keeping
$c_4$ spends 0.045 of the budget; keeping $c_6$ as well would raise the sum to
0.134, above $\delta$.  \method therefore keeps $c_1$ and $c_4$ and regenerates $c_3$,
$c_5$, $c_6$, and $c_7$ after repairing $c_2$, with a miss bound of 0.045.  If the
regenerated $c_6$ has the same value as before, it is kept unchanged.

\paragraph{Repairs.}
Two counterexamples are stored for $c_2$: $e_1$ from the refuting probe and $e_2$
from an earlier refutation of a different version of $c_2$ under the same
premises.  Repair $r_1$ holds under $e_1$ but fails under $e_2$, which execution
reveals without a judge; $r_2$ holds under both and is sent to the judge, which
accepts it.

\section{Edge Model and Probes}
\label{app:edges}

\paragraph{Features.}
For a pair $j<i$, the edge model uses whether the compiler listed the edge and
its stated confidence, whether $c_i$ mentions a number, variable, unit, or entity
first introduced by $c_j$, whether $c_j$ is an assumption of a case split that is
still open at $c_i$, whether $c_j$ is answer-bearing, the distance $i-j$, and the
claim types.  A logistic model over these features is fitted on 768
development problems and recalibrated by isotonic regression on 256 others,
stratified by family, separately for listed and unlisted pairs.

\paragraph{Edge probes.}
An edge probe shows the problem, $c_k$, and $c_j$, and asks whether $c_j$ would
still be justified if $c_k$ were false, answering yes, no, or unsure.  Its true
and false positive rates are estimated on the development dependencies; an
unsure answer leaves $\pi_{kj}$ unchanged.  Probes are generated greedily and
capped at a few dozen tokens.

\paragraph{Exposure during drafting.}
The estimate $\hat F_t$ combines a predictor of the remaining draft length, fitted
on development drafts, with the edge model's average probability that a later
claim of each type depends on a claim of $c_t$'s type at its position.

\section{Proofs}
\label{app:proofs}

\paragraph{Proposition~\ref{prop:reach}.}
Fix $j$ and proceed in topological order.  For $i=j$, $\rho_{jj}=\rb_{jj}=1$.  For
$i>j$, let $A_k$ be the event that $c_j$ reaches $c_k$ and the edge $(k,i)$ is
present, for $j\le k<i$; then $\{c_j\leadsto c_i\}=\bigcup_kA_k$.  Each $A_k$ is an
increasing event in the product space of independent edges, so the complements
$A_k^c$ are decreasing, and the Harris inequality gives
$\Pr[\bigcap_kA_k^c]\ge\prod_k\Pr[A_k^c]$.  The event that $c_j$ reaches $c_k$ is
determined by edges into claims at positions at most $k$, and the edge $(k,i)$
points into $c_i$, so the two are independent and
$\Pr[A_k]=\pi_{ki}\rho_{jk}$.  Hence
\begin{align*}
\rho_{ji}&=1-\Pr\Bigl[\bigcap_kA_k^c\Bigr]\le1-\prod_k\bigl(1-\pi_{ki}\rho_{jk}\bigr)\\
&\le1-\prod_k\bigl(1-\pi_{ki}\rb_{jk}\bigr)=\rb_{ji},
\end{align*}
where the second inequality uses the induction hypothesis
$\rho_{jk}\le\rb_{jk}$ and monotonicity.  If at most one $k$ has
$\pi_{ki}\rho_{jk}>0$, the union is a single event and the first inequality is an
equality; by induction, so is the second.

\paragraph{Proposition~\ref{prop:rollback}.}
Let the kept set be chosen greedily by $t_j/\rb_{rj}$ until the first claim that
does not fit, and let $V_g$ be its value, $V_f$ the fractional optimum, and $V^\star$
the integral optimum.  The fractional optimum takes the greedy set and a fraction
of the next claim, so $V_f\le V_g+\max_jt_j$, and $V^\star\le V_f$.  Regenerated tokens
equal the total tokens after $c_r$ minus the kept value, so the greedy rollback
regenerates at most $\max_jt_j$ more than the optimal one.

\section{Dependency Annotation}
\label{app:annotation}

The diagnostic subset has 50 test problems per task.  Two annotators
independently mark the direct dependencies between the compiled claims of each
problem, and a third adjudicates disagreements.  Annotation starts from
machine-derived graphs where they exist: proof provenance for ProofWriter and
the simulator's state lineage for Blocksworld.  GSM8K edges are derived by hand
from the justification of each claim, and HumanEval edges from static calls and
dynamic data and control traces, corrected by hand.  The adjudicated DAG is the
oracle graph, and all dependency diagnostics, including the repair-level miss,
are computed on this subset only.

\end{document}